\documentclass[conference,onecolumn]{IEEEtran}

\usepackage{cite}
\usepackage{amsmath,amssymb,amsfonts}
\usepackage{algorithmic}
\usepackage{graphicx}
\usepackage{textcomp}
\usepackage{xcolor}
\usepackage{url}
\usepackage{booktabs}
\usepackage{array}
\usepackage{tabularx}
\usepackage{placeins}
\usepackage{float}
\usepackage{titlesec}

\titleformat{\section}{\normalfont\large\raggedright}{\thesection}{1em}{}
\titleformat{\subsection}{\normalfont\normalsize\raggedright}{\thesubsection}{1em}{}
\titleformat{\subsubsection}{\normalfont\normalsize\raggedright}{\thesubsubsection}{1em}{}
\titlespacing*{\section}{0pt}{*3}{*1.2}
\titlespacing*{\subsection}{0pt}{*2}{*1}
\titlespacing*{\subsubsection}{0pt}{*1.5}{*0.8}

\begin{document}

\title{Unified Grasp Planning: Feasibility-Aware Refinement for Dexterous Grasping}

\author{%
\IEEEauthorblockN{Swapnil Mane\textsuperscript{1,*}, Malak Mansour\textsuperscript{1},
Ashok Kumar Saini\textsuperscript{1}, Aditya Narendra\textsuperscript{1}\\
Fares Abu-Dakka\textsuperscript{2}, Cesare Stefanini\textsuperscript{1},
Abdeldjallil Naceri\textsuperscript{3}, Abdalla Swikir\textsuperscript{1}}
\IEEEauthorblockA{%
\textsuperscript{1}Mohamed bin Zayed University of Artificial Intelligence (MBZUAI)\\
\textsuperscript{2}New York University Abu Dhabi (NYUAD)\\
\textsuperscript{3}Abu Dhabi University\\
\textsuperscript{*}Corresponding author (\texttt{swapnil.mane@mbzuai.ac.ae})}}

\maketitle

\noindent\textbf{Abstract---} \textbf{A dexterous grasp generated around an isolated object may be unreachable or collision-prone when executed by a mounted manipulator. Unified Grasp Planning (UGP) builds on DexGraspNet's hand-object energies to refine final hand and manipulator configurations under robot and scene constraints. We separately evaluate five-gate acceptance, simulated lifting, and conditional hardware transfer. Across 23 reconstructed household objects, UGP achieves 626/1,150 simulated lifts (54.43\%) versus 494/1,150 (42.96\%) for DexGraspNet, an increase of 11.48 percentage points. In a five-object comparison, UGP achieves 165/250 lifts versus 143/250. Hardware testing of simulation-successful grasps yields 21/25 successes for UGP and 18/25 for DexGraspNet. These pipeline-level results do not isolate the effect of refinement from execution control, and endpoint feasibility does not guarantee successful lifting.}\par
\vspace{0.25\baselineskip}
\noindent\textbf{Index Terms---} \textbf{Dexterous grasping, feasibility-aware refinement, robot-aware planning, tabletop manipulation, motion planning.}


\section{Introduction}
\label{sec:introduction}

Dexterous grasp synthesis and robot execution impose related but distinct
requirements. The hand must establish useful contacts with the object,
while the supporting manipulator must reach the corresponding wrist pose,
respect joint limits, avoid the scene, and admit an approach and lift.
Consequently, a plausible hand-object configuration is only one part of
a deployable grasp.

\begin{figure}[t]
\centering
\includegraphics[width=0.65\columnwidth]{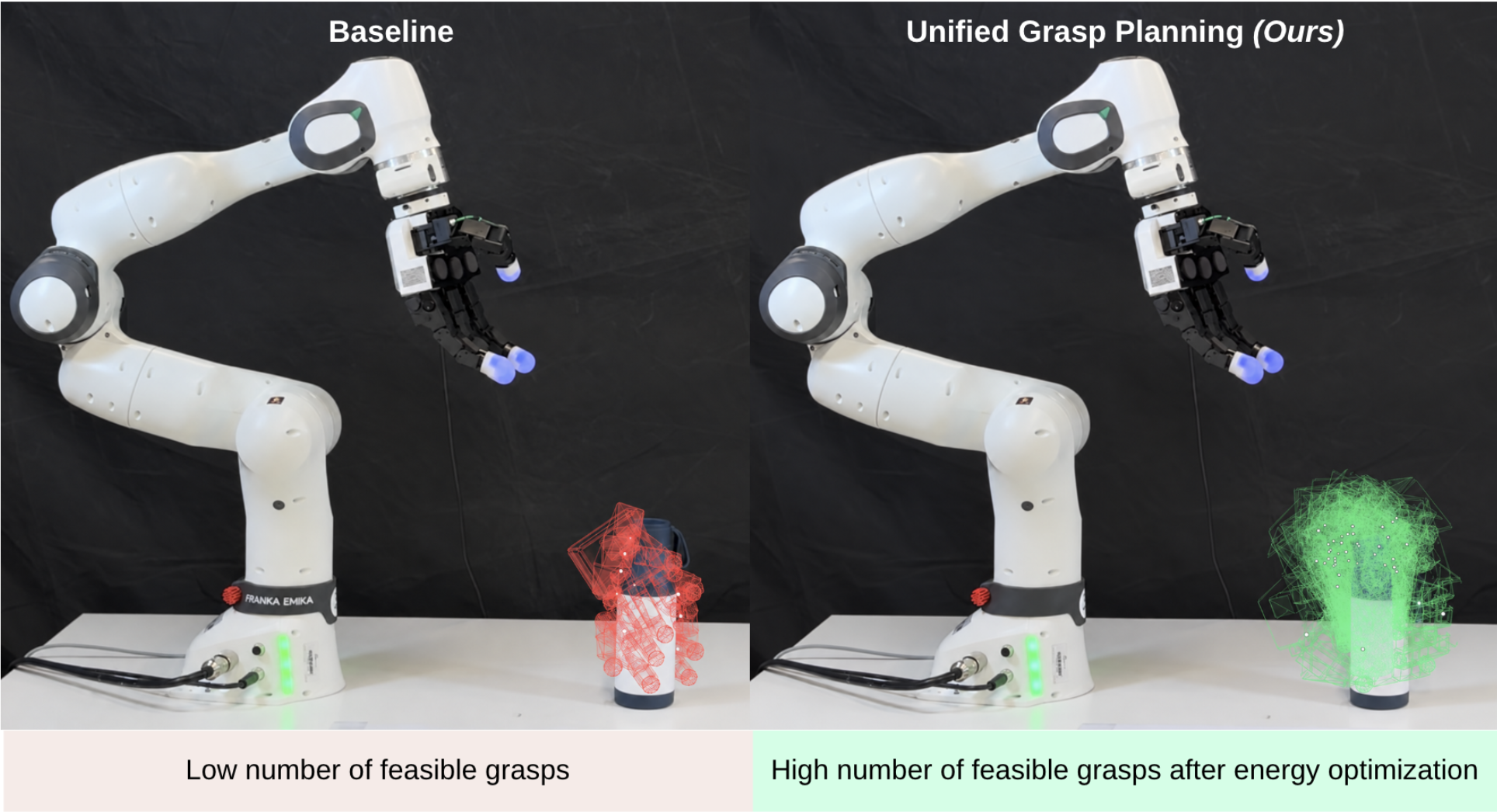}%
\caption{Comparison of grasp feasibility for the object-centric baseline (left, red) and UGP (right, green). The baseline retains fewer feasible grasps after filtering, whereas UGP refines candidates under robot and scene constraints while preserving object contacts, making more grasp options available for execution.}
\label{fig:ugp_motivation}
\vspace{-1.5mm}
\end{figure}

Object-centric optimization provides a useful foundation for this task.
In particular, DexGraspNet combines contact-quality and geometric penalties
to generate dexterous grasps~\cite{wang2023dexgraspnet}. When these grasps
are transferred to a mounted robot, however, table interference, arm
collisions, or kinematic limitations can invalidate otherwise useful
candidates. With post-generation filtering, grasps that fail reachability or collision checks are rejected rather than adjusted to satisfy those constraints. Figure~\ref{fig:ugp_motivation}
illustrates how \emph{Unified Grasp Planning} (UGP) increases the number of feasible grasp options by
refining candidates with robot and scene constraints while preserving
their object contacts, rather than simply discarding infeasible candidates.

We investigate whether robot-level requirements can be incorporated into grasp refinement while retaining DexGraspNet’s original object-centric grasp-quality objective. UGP adds paired-endpoint kinematic, workspace, table-clearance, collision, joint-limit, and posture terms to guide the joint refinement of the Allegro grasp and the Franka configurations at pregrasp and grasp. This refinement aims to improve feasibility under robot and scene constraints through per-object optimization, without requiring object-specific model training.

The main contributions are:
\begin{itemize}
    \item A robot- and scene-aware objective that jointly refines hand and manipulator configurations while retaining the DexGraspNet grasp objective to adapt candidates to kinematic, table clearance, collision, and joint-limit constraints while maintaining contact quality, with independent hard checks determining feasibility. 
    \item A 23-object evaluation reporting five-gate acceptance, simulated lift success, and computational cost.
    \item A five-object ablation and conditional sim-to-real study characterizing remaining planning, collision, joint-limit, and retention failures.
\end{itemize}


\begin{figure}[t]
    \centering
    \includegraphics[width=1\columnwidth]{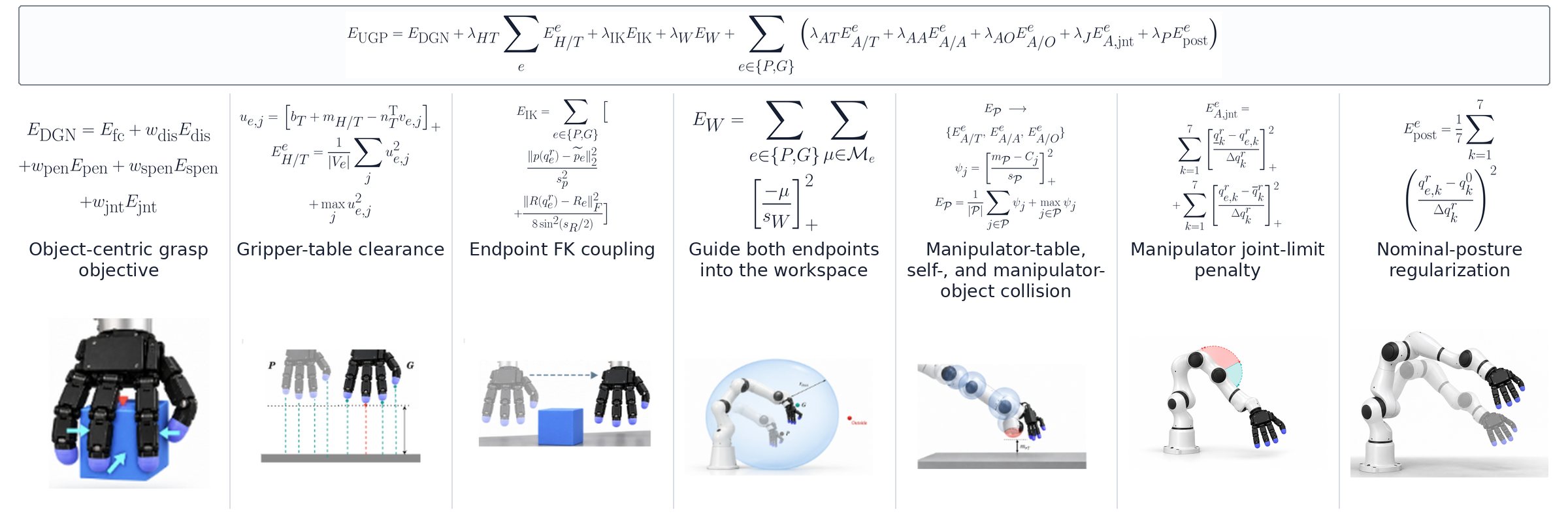}%
    \caption{Overview of the proposed UGP energy. From left to right: object-centric grasp objective, gripper-table clearance, endpoint forward-kinematics coupling, workspace guidance, manipulator-table, self-, and manipulator-object collision avoidance, manipulator joint-limit penalty, and nominal-posture regularization.}

    \label{fig:ugp_energy}
    \vspace{-2mm}
\end{figure}

\section{Related Work}
\label{sec:related_work}

\paragraph{Object-centric dexterous grasp synthesis}
Classical approaches characterize contact quality using force-closure and wrench-space criteria, including the Ferrari-Canny metric~\cite{ferrari1992planning}. GraspIt! extended these ideas to multi-fingered grasp planning and evaluation in simulation~\cite{miller2004graspit,ciocarlie2009posture}. More recently, differentiable force-closure objectives enabled direct optimization of high-dimensional hand configurations~\cite{liu2021dfc}. DexGraspNet scales this approach and adds penalties for contact distance, penetration, self-penetration, and joint-limit violations~\cite{wang2023dexgraspnet}. UGP retains the DexGraspNet objective to evaluate hand-object grasp quality.

\paragraph{Contact, uncertainty, and scene-aware grasping}
Recent methods incorporate richer physical and environmental information into dexterous grasp synthesis. Grasp'D uses differentiable contact simulation~\cite{turpin2022graspd}, SpringGrasp optimizes compliant pregrasps under shape uncertainty~\cite{chen2024springgrasp}, and BODex jointly optimizes contact forces and hand configurations~\cite{chen2025bodex}. Other approaches address incomplete observations. For example, UNCLE-Grasp uses shape-completion uncertainty to filter grasps for occluded strawberries~\cite{unclegrasp}. Related work combines single-view shape completion with transferable grasp-pose prediction for underactuated anthropomorphic grippers~\cite{hidalgocarvajal2023}. DDGC~\cite{lundell2021ddgc}, DexGraspNet~2.0~\cite{zhang2025dexgraspnet2}, and DexGrasp Anything~\cite{zhong2025dexgraspanything} further incorporate clutter or scene information. However, accounting for contact, uncertainty, or clutter does not by itself ensure that the supporting manipulator can reach the grasp without collisions. 

\paragraph{Robot-aware refinement and execution}
Robot-aware grasp planning considers whether the entire robot can reach and execute a grasp in the surrounding scene. FRoGGeR optimizes grasp robustness while enforcing robot feasibility constraints~\cite{li2023frogger}. Related optimization-based work jointly plans grasp locations, robot configurations, and collision-free motions for parallel grippers~\cite{zimmermann2020multilevel}. For multifingered grippers, Li et al. combine grasp prediction with a learned reachability evaluator to select stable grasps that the robot can reach~\cite{li2023reachability}. Arm-aware guided dexterous grasp generation adds manipulator and scene guidance to pretrained models that do not account for the arm~\cite{jia2026armaware}. On the execution side, DextrAH-G combines reinforcement learning with geometric fabric controllers to coordinate arm-hand motion while addressing collision avoidance and joint constraints~\cite{lum2024dextrahg}. UGP follows this broader direction, so its contribution is not robot awareness alone. Instead, it combines the original grasp objective with refinement of both pregrasp and final grasp configurations, followed by separate feasibility checks for both configurations.






\section{Unified Grasp Planning}
\label{sec:methodology}
UGP extends DexGraspNet's grasp-quality objective with robot- and scene-aware energy terms that jointly refine the Allegro grasp and the Franka configurations at the pregrasp and grasp poses. These terms guide refinement toward reachable, collision-free configurations while retaining the original hand-object grasp objective. After refinement, candidates undergo the five evaluation gates: pregrasp reachability, grasp reachability, Franka-table clearance, Franka-Allegro clearance, and Allegro-table clearance. Accepted candidates are then evaluated through motion planning and simulated lifting, since passing the endpoint checks does not guarantee a collision-free connecting trajectory or successful object lifting. Figure~\ref{fig:ugp_energy} summarizes the energy terms used during refinement.

Throughout this section, $P$ and $G$ denote the pregrasp and final-grasp endpoints. Let $B$, $O$, and $H$ denote frames attached to the Franka base, object, and Allegro hand, while $A$ and $T$ denote the arm and table in energy and clearance notation. Unless stated otherwise, poses and collision geometry are expressed in $B$.

\subsection{Grasp and Robot Representation}
\label{sec:ugp_representation}

An object-relative grasp candidate is
\begin{equation}
x_H =
\left(t_H,r_{6D},q_H,c\right),
\label{eq:gripper_state}
\end{equation}

where $t_H\in\mathbb{R}^{3}$ is the wrist position expressed in $O$, $r_{6D}\in\mathbb{R}^{6}$ encodes its orientation, $q_H\in\mathbb{R}^{16}$ contains the Allegro joint angles, and $c$ stores discrete contact-candidate indices for the index, middle, ring, and thumb pools. Orthogonalizing $r_{6D}$ gives $R_H\in SO(3)$, the rotation from $H$ to $O$, where $SO(3)$ is the three-dimensional rotation group~\cite{zhou2019continuity}.

Given the estimated object pose ${}^{B}T_O$, the final hand target is
\begin{equation}
{}^{B}T_G
=
{}^{B}T_O\,{}^{O}T_H(x_H),
\label{eq:grasp_transform}
\end{equation}

where ${}^{B}T_O$ maps coordinates from $O$ to $B$, ${}^{O}T_H(x_H)$ maps from $H$ to $O$, and ${}^{B}T_G$ is the final grasp target in $B$. These homogeneous rigid transforms include fixed calibration, wrist, and mounting offsets. Let $p_G\in\mathbb{R}^{3}$ and $R_G\in SO(3)$ be the resulting wrist position and orientation.

The corresponding open-hand pregrasp is
\begin{equation}
p_P=p_G-dR_Ge_z,
\qquad
R_P=R_G,
\qquad
q_H^P=q_{H,\mathrm{open}},
\label{eq:paired_pregrasp}
\end{equation}

where $p_P\in\mathbb{R}^{3}$ and $R_P\in SO(3)$ are the pregrasp wrist pose, $q_H^P$ is its hand configuration, and $q_{H,\mathrm{open}}$ is the prescribed open-hand configuration. The vector $e_z=[0,0,1]^\mathsf{T}$ is the hand-local approach axis. The distance $d$ is sampled once per candidate from $\mathcal{U}[d_{\min},d_{\max}]$, the uniform distribution between the minimum and maximum pregrasp distances, and held fixed during optimization.

The complete optimization state is
\begin{equation}
x=\left(x_H,q_P^r,q_G^r\right),
\qquad
q_P^r,q_G^r\in\mathbb{R}^{7},
\label{eq:complete_state}
\end{equation}
where $q_P^r$ and $q_G^r$ contain the seven Franka joint angles at pregrasp and grasp. The superscript $r$ distinguishes robot-arm configurations from hand configurations.

UGP retains the original DexGraspNet grasp objective~\cite{wang2023dexgraspnet},
\begin{equation}
\begin{split}
E_{\mathrm{DGN}}
={}&E_{\mathrm{fc}}
+w_{\mathrm{dis}}E_{\mathrm{dis}}
+w_{\mathrm{pen}}E_{\mathrm{pen}}\\
&+w_{\mathrm{spen}}E_{\mathrm{spen}}
+w_{\mathrm{jnt}}E_{\mathrm{jnt}},
\end{split}
\label{eq:dgn_objective}
\end{equation}

where $E_{\mathrm{fc}}$, $E_{\mathrm{dis}}$, $E_{\mathrm{pen}}$, $E_{\mathrm{spen}}$, and $E_{\mathrm{jnt}}$ penalize force imbalance, contact distance, hand-object penetration, hand self-penetration, and Allegro joint-limit violations. The coefficients $w_{\mathrm{dis}}$, $w_{\mathrm{pen}}$, $w_{\mathrm{spen}}$, and $w_{\mathrm{jnt}}$ weight their corresponding terms; $E_{\mathrm{fc}}$ has unit weight. UGP retains these terms and adds the objectives below.

\subsection{Robot-Aware Objective and Gradient Coupling}
\label{sec:ugp_objective}

Reducing the mismatch between the target wrist pose and arm forward kinematics can move the hand away from the object. UGP limits this effect by blocking gradients through the final wrist translation in the following targets:
\begin{equation}
\widetilde p_G=\operatorname{sg}(p_G),
\qquad
\widetilde p_P=\operatorname{sg}(p_G)-dR_Ge_z,
\label{eq:stop_gradient}
\end{equation}

where $\operatorname{sg}(\cdot)$ returns its input with zero derivative, and $\widetilde p_G$ and $\widetilde p_P$ are the grasp and pregrasp position targets used by the coupled objectives. These objectives cannot update $p_G$ through this path, but can update arm joints and the orientation-dependent pregrasp offset. Other terms can still change wrist translation; orientation, finger joints, and contact indices can also change. The final contact checks therefore establish acceptable quality without guaranteeing preservation of the initial contact set.

\paragraph{Gripper-table clearance}
Let the table plane be $n_T^\mathsf{T}v=b_T$, where $v\in\mathbb{R}^3$ is a point on the plane, $n_T$ is its upward unit normal, and $b_T$ is its offset from the base origin. Let $V_e$ contain the transformed Allegro surface and collision points at endpoint $e$, with $v_{e,j}$ its $j$th point. For required clearance $m_{H/T}$, define the deficit
\begin{equation}
u_{e,j}
=
\left[
b_T+m_{H/T}-n_T^\mathsf{T}v_{e,j}
\right]_+,
\qquad
[z]_+=\max(0,z).
\label{eq:gripper_table_deficit}
\end{equation}

where $[z]_+$ is the positive part of scalar $z$, so $u_{e,j}$ is the clearance deficit of point $j$. The endpoint energy is
\begin{equation}
E_{H/T}^{e}
=
\frac{1}{|V_e|}
\sum_j u_{e,j}^{2}
+
\max_j u_{e,j}^{2}.
\label{eq:gripper_table_energy}
\end{equation}

Here, $|V_e|$ is the number of sampled points. The mean penalizes distributed interference, while the maximum captures the worst violation.

\paragraph{Endpoint kinematic coupling}
Let $F$ denote Franka forward kinematics, with $F(q_e^r)=(p(q_e^r),R(q_e^r))$ returning the wrist position and orientation for arm configuration $q_e^r$. The paired endpoint energy is
\begin{equation}
E_{\mathrm{IK}}
=
\sum_{e\in\{P,G\}}
\left[
\frac{\|p(q_e^r)-\widetilde p_e\|_2^2}{s_p^2}
+
\frac{\|R(q_e^r)-R_e\|_F^2}
     {8\sin^2(s_R/2)}
\right],
\label{eq:ik_energy}
\end{equation}

where $s_p>0$ and $s_R>0$ normalize position and orientation errors, and $\|\cdot\|_2$ and $\|\cdot\|_F$ are the Euclidean and Frobenius norms. The rotation-matrix residual avoids differentiating an inverse-cosine error near zero. Because this is a finite penalty, the independent endpoint variables may differ slightly; separate IK tolerances determine acceptance.

\paragraph{Workspace prior}
The workspace term provides a coarse reachability prior before exact IK verification. For endpoint $e$, define
\begin{equation}
z_e=\widetilde p_e-p_S,
\qquad
\rho_e=\|z_e\|_2,
\qquad
\rho_{xy,e}=\|(z_{e,x},z_{e,y})\|_2,
\label{eq:workspace_coordinates}
\end{equation}

where $p_S\in\mathbb{R}^3$ is the Franka shoulder position, $z_e$ is the shoulder-relative target, $\rho_e$ is its radial distance, and $\rho_{xy,e}$ is its distance in the $xy$ plane. The components $z_{e,x}$, $z_{e,y}$, and $z_{e,z}$ use the base-frame axes. The signed workspace margins are
\begin{equation}
\begin{split}
\mathcal{M}_e=\{&
\rho_e-r_{\min},
\;r_{\max}-\rho_e,
\;\rho_{xy,\max}-\rho_{xy,e},\\
&z_{e,x}-x_{\min},
\;x_{\max}-z_{e,x},
\;y_{\max}-|z_{e,y}|,\\
&z_{e,z}-z_{\min},
\;z_{\max}-z_{e,z}
\}.
\end{split}
\label{eq:workspace_margins}
\end{equation}

Here, $r_{\min}$ and $r_{\max}$ bound radial distance, $\rho_{xy,\max}$ bounds horizontal distance, $x_{\min},x_{\max}$ and $z_{\min},z_{\max}$ bound the corresponding coordinates, and $y_{\max}$ bounds $|z_{e,y}|$. Each margin $\mu\in\mathcal{M}_e$ is nonnegative when satisfied. The workspace energy is
\begin{equation}
E_W
=
\sum_{e\in\{P,G\}}
\sum_{\mu\in\mathcal{M}_e}
\left[
\frac{-\mu}{s_W}
\right]_+^2 ,
\label{eq:workspace_energy}
\end{equation}

where $s_W>0$ is a distance scale. The energy is zero inside the workspace and increases with boundary violations. Under Eq.~\eqref{eq:stop_gradient}, the final-grasp term cannot update the detached $p_G$, but still affects proposal acceptance; the pregrasp term retains orientation dependence. This prior does not replace IK checks using multiple seeds.

\paragraph{Robot and scene collisions}
Franka links are represented by collision spheres. For sphere $i$, let $c_i\in\mathbb{R}^3$ be its center and $r_i$ its radius. For an axis-aligned box, let $o\in\mathbb{R}^3$ be its center and $h\in\mathbb{R}^3$ its half extents. Define
\begin{equation}
\begin{split}
\delta_i &= |c_i-o|-h,\\
d_{\mathrm{box}}(c_i)
&=
\|[\delta_i]_+\|_2
+
\min\!\left(\max_k\delta_{i,k},0\right),\\
C_i&=d_{\mathrm{box}}(c_i)-r_i ,
\end{split}
\label{eq:sphere_box_clearance}
\end{equation}

where $\delta_i$ contains the componentwise distances beyond the box extents; $|\cdot|$ and $[\cdot]_+$ act componentwise, and $k\in\{1,2,3\}$ indexes a coordinate. The signed point-to-box distance is $d_{\mathrm{box}}$, and $C_i$ is the sphere-box clearance, with $C_i>0$ indicating separation. For an oriented object box, $c_i$ is first expressed in the object frame.

For each collision interaction, $\mathcal{P}$ indexes its collision primitives or primitive pairs, distinct from the pregrasp endpoint $P$. Let $C_j$ be the signed clearance of check $j\in\mathcal{P}$, $m_{\mathcal{P}}$ its required clearance, and $s_{\mathcal{P}}>0$ its normalization scale. Define
\begin{equation}
\psi_j
=
\left[
\frac{m_{\mathcal{P}}-C_j}
{s_{\mathcal{P}}}
\right]_+^2,
\label{eq:clearance_hinge}
\end{equation}

where $\psi_j$ is the normalized squared clearance deficit. The aggregate energy is
\begin{equation}
E_{\mathcal{P}}
=
\frac{1}{|\mathcal{P}|}
\sum_{j\in\mathcal{P}}\psi_j
+
\max_{j\in\mathcal{P}}\psi_j .
\label{eq:collision_energy}
\end{equation}

Here, $|\mathcal{P}|$ is the number of checks. Applying Eq.~\eqref{eq:collision_energy} to the corresponding sets gives the arm-table $E_{A/T}^{e}$, arm-object $E_{A/O}^{e}$, and arm self-collision $E_{A/A}^{e}$ energies. For self-collision, the clearance between tested spheres $i$ and $j$ is
\begin{equation}
C_{ij}^{A/A}
=
\|c_i-c_j\|_2-r_i-r_j-b_i-b_j,
\label{eq:self_collision_clearance}
\end{equation}

where $c_i,c_j$ are the sphere centers, $r_i,r_j$ their radii, and $b_i,b_j$ their configured link buffers. Kinematically adjacent pairs are excluded. These energies guide refinement; the independent certificate determines acceptance using its collision model and margins.

\paragraph{Franka joint limits and posture}
Let $\underline q^r,\overline q^r\in\mathbb{R}^7$ contain the lower and upper Franka joint limits, $\Delta q^r=\overline q^r-\underline q^r$ their ranges, and $q^0\in\mathbb{R}^7$ the configured nominal posture. For endpoint $e$, $k\in\{1,\ldots,7\}$ indexes arm joints and $q_{e,k}^r$ is joint $k$ of configuration $q_e^r$.
\begin{equation}
\begin{split}
E_{A,\mathrm{jnt}}^{e}
={}&
\sum_{k=1}^{7}
\left[
\frac{\underline q_k^r-q_{e,k}^r}
{\Delta q_k^r}
\right]_+^2\\
&+
\sum_{k=1}^{7}
\left[
\frac{q_{e,k}^r-\overline q_k^r}
{\Delta q_k^r}
\right]_+^2,
\\[1mm]
E_{\mathrm{post}}^{e}
={}&
\frac{1}{7}
\sum_{k=1}^{7}
\left(
\frac{q_{e,k}^r-q_k^0}
{\Delta q_k^r}
\right)^2 .
\end{split}
\label{eq:joint_posture_energy}
\end{equation}

The energy $E_{A,\mathrm{jnt}}^{e}$ penalizes joint-limit violations, while $E_{\mathrm{post}}^{e}$ penalizes normalized deviations from $q^0$ to favor the nominal posture among redundant arm configurations.

Combining the components gives
\begin{equation}
\begin{split}
E_{\mathrm{UGP}}
={}&E_{\mathrm{DGN}}
+\lambda_{HT}\sum_e E_{H/T}^{e}
+\lambda_{\mathrm{IK}}E_{\mathrm{IK}}
+\lambda_W E_W\\
&+\sum_{e\in\{P,G\}}
\Big(
\lambda_{AT}E_{A/T}^{e}
+\lambda_{AA}E_{A/A}^{e}
+\lambda_{AO}E_{A/O}^{e}\\
&\hspace{19mm}
+\lambda_JE_{A,\mathrm{jnt}}^{e}
+\lambda_PE_{\mathrm{post}}^{e}
\Big).
\end{split}
\label{eq:complete_ugp_objective}
\end{equation}

Each $\lambda$ weights the energy it multiplies, and the unqualified endpoint sum runs over $e\in\{P,G\}$. The reported implementation uses $\lambda_{HT}=50{,}000$, $\lambda_{\mathrm{IK}}=1$, $\lambda_W=25$, $\lambda_{AT}=25$, $\lambda_{AA}=\lambda_{AO}=\lambda_J=1$, and $\lambda_P=0.05$.
Franka-Allegro clearance is not optimized directly; it is checked as a pass-or-fail condition after refinement.

\begin{figure}[t]
\centering
\includegraphics[width=0.65\columnwidth]{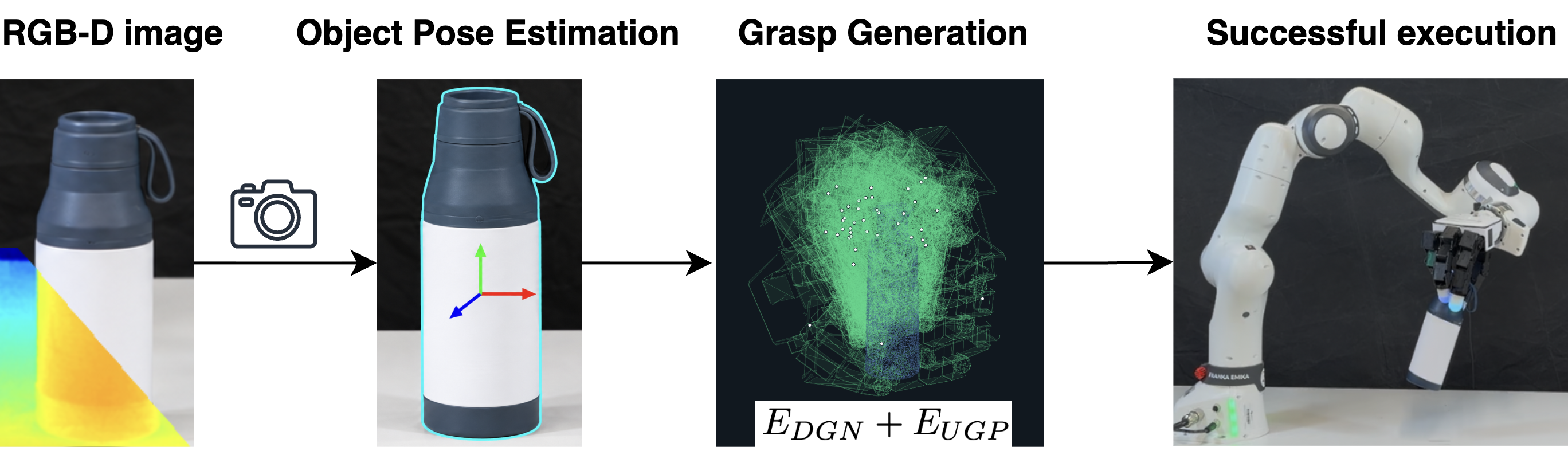}
\par\smallskip
{\footnotesize (a) Perception-to-execution pipeline}\par\smallskip
\includegraphics[width=0.65\columnwidth]{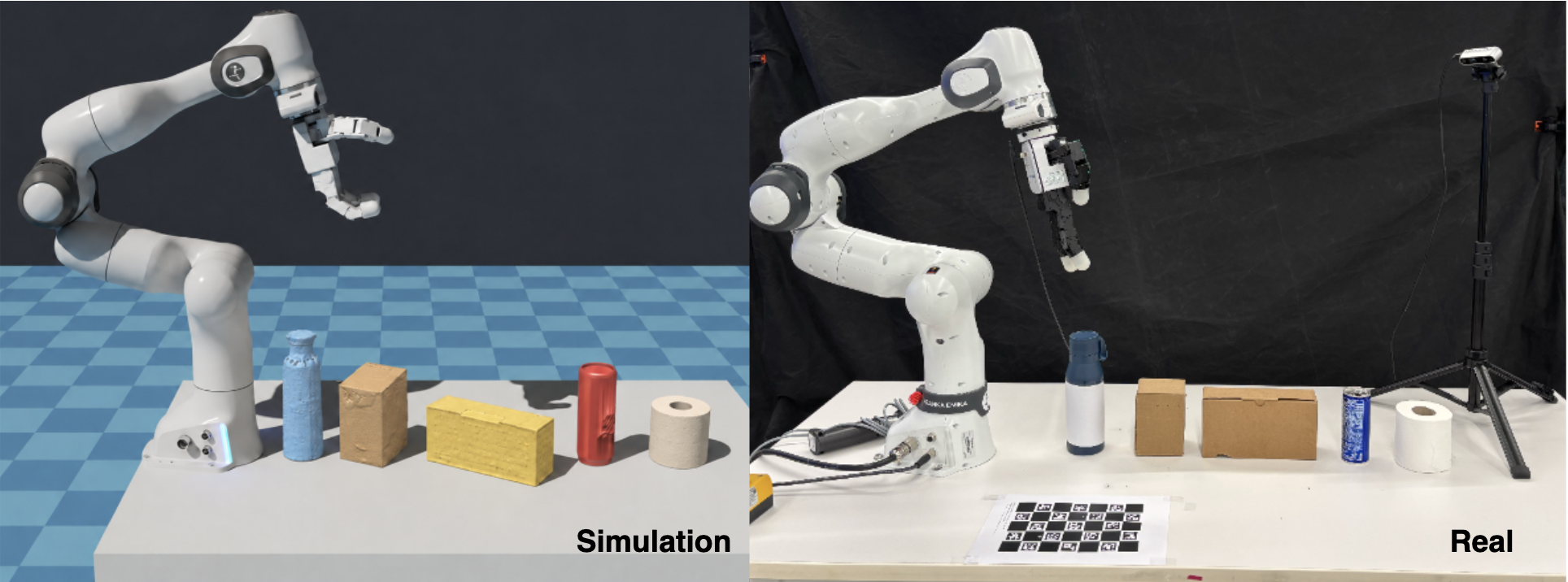}
\par\smallskip
{\footnotesize (b) Simulation and real-robot setup}
\caption{Shared Franka-Allegro perception-to-execution pipeline (a) and simulation and real-robot platforms (b). The images illustrate the experimental setup rather than the complete evaluated object cohorts.}
\label{fig:five_object_setup}
\end{figure}

\subsection{Joint Optimization}
\label{sec:ugp_optimization}

The Allegro grasp state and both Franka endpoint configurations are optimized jointly. At iteration $k$, let $x_k$ be the current state and $E_k=E_{\mathrm{UGP}}(x_k)$ its energy. For a continuous variable block $z$, UGP maintains an exponential second moment of the gradient and proposes
\begin{equation}
\begin{split}
v_k&=\mu v_{k-1}+(1-\mu)(\nabla_zE_k)^2,\\
z'&=z-\eta_k
\frac{\nabla_zE_k}{\sqrt{v_k}+\epsilon},
\end{split}
\label{eq:adaptive_update}
\end{equation}

where $v_k$ is the second-moment vector, initialized by $v_0=\mathbf{0}$; $\mu\in[0,1)$ is its decay factor, $\eta_k>0$ is the step size, $\epsilon>0$ is a numerical-stability constant, $\nabla_zE_k$ is the gradient with respect to $z$, and $z'$ is the proposed variable value. Squares, square roots, and division act elementwise. The symbol $\mu$ here is distinct from the workspace-margin variable in Eq.~\eqref{eq:workspace_energy}.

Contact indices are switched stochastically within their digit pools, and Allegro and Franka joints are projected onto their valid ranges after each proposal. A proposal with total energy $E'$ is accepted from the current energy $E$ with probability
\begin{equation}
P_{\mathrm{acc}}
=
\min\left\{
1,
\exp\left(
\frac{E-E'}{T_k}
\right)
\right\},
\label{eq:annealed_acceptance}
\end{equation}

where $P_{\mathrm{acc}}$ is the acceptance probability and $T_k>0$ is a decaying annealing temperature that controls acceptance of higher-energy proposals~\cite{kirkpatrick1983annealing}. Rejection restores the complete Allegro state, contact indices, open pregrasp state, and both Franka configurations. Robot and scene terms therefore affect both proposals and acceptance, subject to Eq.~\eqref{eq:stop_gradient}.

\subsection{Independent Feasibility Certificate}
\label{sec:ugp_certificate}

The weighted objective guides optimization, but a low total energy can hide an individual violation. UGP therefore checks each candidate $i$ using Boolean predicates, where $1$ means pass, $0$ means fail, $\land$ denotes logical AND, and $[\text{condition}]$ is true when the enclosed condition holds. The grasp-level predicate $\mathcal{G}_i$ is
\begin{equation}
\mathcal{G}_i
=
\mathcal{C}_i^{\mathrm{contact}}
\land
\mathcal{C}_i^{H/T}
\land
\mathcal{C}_i^{d}
\land
\mathcal{C}_i^{H,\mathrm{lim}},
\label{eq:grasp_certificate}
\end{equation}

where $\mathcal{C}_i^{\mathrm{contact}}$ checks final hand-object contact quality:
\begin{equation}
\mathcal{C}_i^{\mathrm{contact}}
=
[E_{\mathrm{fc}}\leq0.3]
\land
[E_{\mathrm{dis}}\leq0.005\,\mathrm{m}]
\land
[E_{\mathrm{pen}}\leq0.001\,\mathrm{m}].
\label{eq:contact_certificate}
\end{equation}

The three energies in Eq.~\eqref{eq:contact_certificate} are evaluated for candidate $i$. The predicates $\mathcal{C}_i^{H/T}$, $\mathcal{C}_i^d$, and $\mathcal{C}_i^{H,\mathrm{lim}}$ check hand-table clearance at both endpoints, the configured pregrasp distance, and hand joint limits. For each endpoint $e$, let $s$ index the tested Franka IK solutions. The predicate $\mathcal{S}_{i,e,s}$ passes only if solution $s$ satisfies
\begin{equation}
\begin{split}
\mathcal{S}_{i,e,s}
={}&
G_{\mathrm{IK}}
\land G_{\mathrm{lim}}
\land G_{A/A}
\land G_{A/H}\\
&\land G_{A/T}
\land G_{H/T}
\land G_{A/O}
\land G_{H/O}^{e}.
\end{split}
\label{eq:seed_certificate}
\end{equation}

Here, $G_{\mathrm{IK}}$ checks the IK residual, $G_{\mathrm{lim}}$ arm joint limits, $G_{A/A}$ arm self-collision, $G_{A/H}$ arm-hand clearance, $G_{A/T}$ arm-table clearance, $G_{H/T}$ hand-table clearance, $G_{A/O}$ arm-object clearance, and $G_{H/O}^e$ the endpoint-specific hand-object condition. Their $i,e,s$ indices are omitted for brevity. The pregrasp must remain separated from the object, while final-grasp contact is permitted. Endpoint feasibility requires at least one tested IK solution to pass all checks:
\begin{equation}
\mathcal{E}_i^{e}
=
\bigvee_s \mathcal{S}_{i,e,s}.
\label{eq:endpoint_certificate}
\end{equation}

where $\bigvee_s$ denotes logical OR over the tested solutions. The complete certificate $\mathcal{F}_i$ is
\begin{equation}
\boxed{
\mathcal{F}_i
=
\mathcal{G}_i
\land
\mathcal{E}_i^{P}
\land
\mathcal{E}_i^{G}.
}
\label{eq:complete_certificate}
\end{equation}

Within each endpoint, all conditions must hold for the same Franka configuration. The position and orientation tolerances are $5\,\mathrm{mm}$ and $0.05\,\mathrm{rad}$. Required clearances are $10\,\mathrm{mm}$ for hand-table and arm-table, $2\,\mathrm{mm}$ for arm-hand and arm-object, and $2\,\mathrm{mm}$ between the open pregrasp hand and object.

Finger-finger collision and final hand-object collision are excluded from Eq.~\eqref{eq:seed_certificate}. Swept-path feasibility and dynamic lift success are evaluated separately. The certificate therefore applies only to its modeled geometry, exclusions, margins, and tested IK solutions.

\subsection{Certified Output and Controlled Baseline}
\label{sec:ugp_output}

Let $M$ be the number of generated candidates, indexed by source order $i\in\{1,\ldots,M\}$. The certified index set is
\begin{equation}
\mathcal{I}_F
=
\left\{
i\in\{1,\ldots,M\}:\mathcal{F}_i=1
\right\}
\label{eq:certified_set}
\end{equation}
For a requested output size $K$, define
\begin{equation}
\operatorname{UGP}(K)
=
\begin{cases}
\operatorname{first}_K
\left(
\operatorname{sort}_{(E_i,i)}
\mathcal{I}_F
\right),
&|\mathcal{I}_F|\geq K,\\[1mm]
\mathrm{failure},
&|\mathcal{I}_F|<K.
\end{cases}
\label{eq:exact_k_output}
\end{equation}
Here, $|\mathcal{I}_F|$ is the number of certified candidates, $E_i$ is candidate $i$'s final total energy, $\operatorname{sort}_{(E_i,i)}$ orders candidates by increasing energy and then source index, and $\operatorname{first}_K$ selects the first $K$. Thus, $\operatorname{UGP}(K)$ returns $K$ certified grasps or failure; energy cannot override acceptance.

DexGraspNet minimizes Eq.~\eqref{eq:dgn_objective} before post-hoc validation. Both pipelines share the external audit, objects, poses, robot model, cuRobo backend~\cite{sundaralingam2023curobo}, trajectory evaluation, controller, and simulator. UGP's internal certificate is an additional selection stage; runtime is not matched.

\begin{figure}[t]
\centering
\includegraphics[width=0.6\columnwidth]{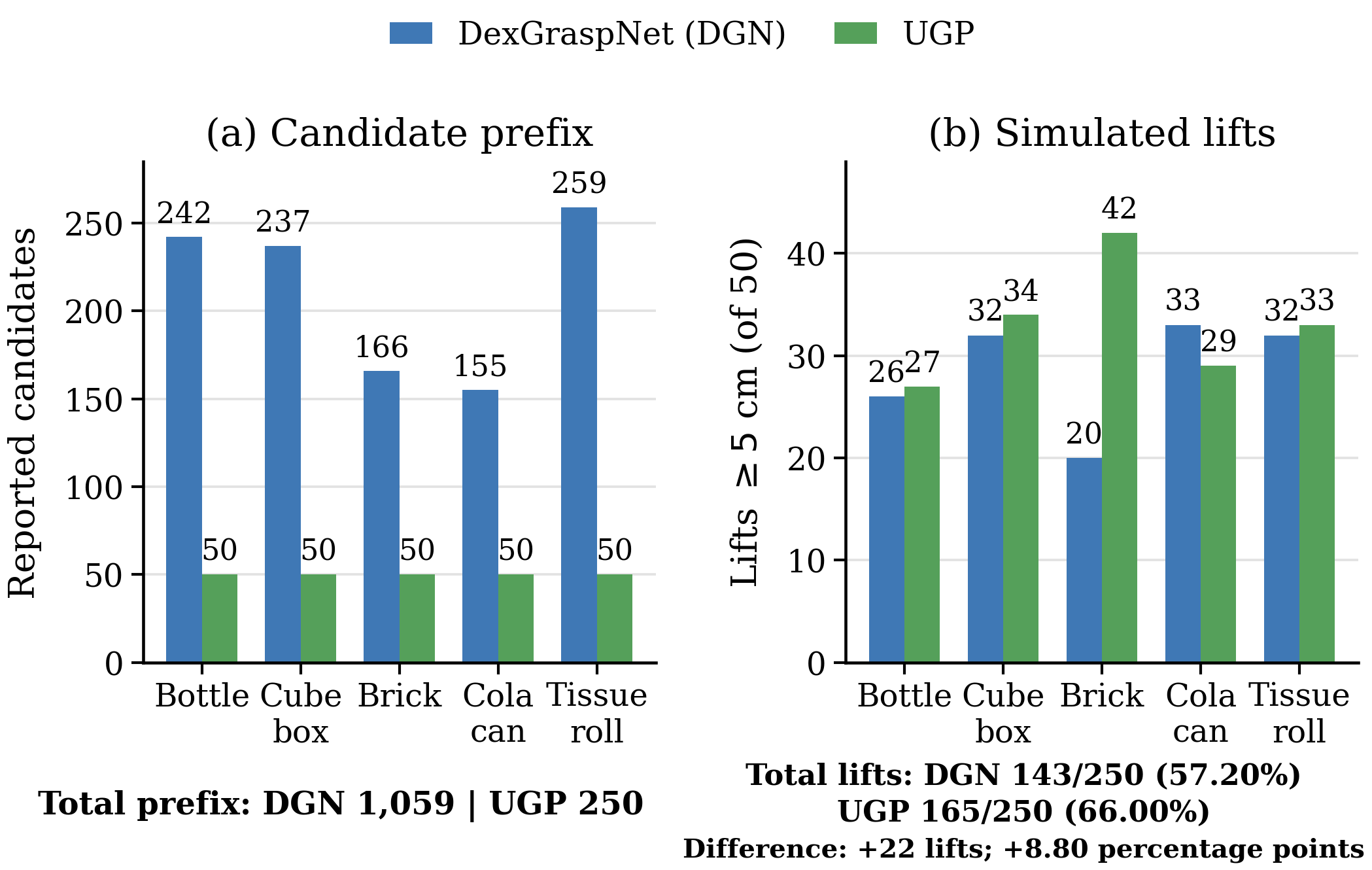}
\caption{Five-object simulation results. Left: reported candidate prefix required to obtain 50 five-gate passes per object. Right: successful lifts among 50 selected grasps per object. Aggregate results are shown below the panels. UGP candidate counts include only reported outputs because internal rejections and restarts were not recorded.}
\label{fig:five_object_comparison}
\end{figure}

\section{Experimental Evaluation}
\label{sec:experimental_results}

We evaluate five-gate checking, simulated lifting, and real-robot transfer. The 23-object and five-object simulation comparisons select 50 five-gate-passing grasps per object. The hardware study evaluates five simulation-successful grasps per method and object. The ablation evaluates 20 candidates per object, including candidates that fail the checks. These experiments are reported separately because their selection rules differ.

\subsection{Objects, execution, and acceptance}

The 23-object benchmark uses custom-reconstructed household-object meshes placed upright in front of the Franka base. These meshes are approximate rigid proxies. Both methods use SAM2 segmentation~\cite{ravi2024sam2}, FoundationPose pose estimation~\cite{wen2024foundationpose}, cuRobo planning~\cite{sundaralingam2023curobo}, and the same Franka-Allegro Isaac Sim environment. The shared perception-to-execution pipeline is shown in Fig.~\ref{fig:five_object_setup}(a).

\paragraph{Five-gate checking}
The external gates are a post-optimization evaluation procedure and are not part of either grasp-generation objective. Let $i$ index a grasp candidate and $e\in\{P,G\}$ denote its pregrasp or final-grasp endpoint. Define $r_i^e\in\{0,1\}$ to equal one when cuRobo finds both a valid endpoint inverse-kinematics solution and a collision-free path from the home configuration to endpoint $e$, and zero otherwise.

For a returned endpoint configuration, let $d_{i,e}^{XY}$ denote the minimum modeled clearance between components $X$ and $Y$, where $e\in\{P,G\}$ and $X,Y\in\{A,H,T\}$. We define the clearance across both endpoints as $d_i^{XY}=\min_{e\in\{P,G\}}d_{i,e}^{XY}$.
If either endpoint configuration is unavailable, the candidate is rejected before the clearance conditions are evaluated.

Let $\mathcal{V}_i\in\{0,1\}$ denote whether candidate $i$ passes the external audit. It is defined as
\begin{equation}
\begin{aligned}
\mathcal{V}_i={}&r_i^P \land r_i^G
\land[d_i^{AT}\geq20\,\mathrm{mm}]\\
&\land[d_i^{AH}\geq2\,\mathrm{mm}]
\land[d_i^{HT}\geq20\,\mathrm{mm}],
\end{aligned}
\label{eq:external_five_gates}
\end{equation}
where $\land$ denotes logical conjunction and $[\cdot]$ equals one when its enclosed condition is true and zero otherwise. Candidate $i$ is accepted when $\mathcal{V}_i=1$.

Brackets denote Boolean conditions. Failure of either independent home-to-endpoint plan rejects the candidate. Allegro finger-finger collision is diagnostic only, and intended mounting contacts are excluded from the arm-hand clearance check. The external table margins differ from UGP's internal $10\,\mathrm{mm}$ margins. Passing the checks does not guarantee a connected pregrasp-to-grasp trajectory or successful lifting.

\paragraph{Execution implementation}
Selected candidates undergo sequential motion planning followed by approach, hand positioning, gradual closure, settling, and lifting. Both methods use configured Allegro joint drives and a closure-displacement gain of two. For the joint-limit-clipped pregrasp and nominal grasp configurations $q_H^P$ and $q_H^G$, the commanded closing target is
\begin{equation}
q_H^{\mathrm{cmd}}=
\operatorname{clip}\!\left(
q_H^P+2(q_H^G-q_H^P),
\underline{q}_H,\overline{q}_H
\right).
\label{eq:execution_closure}
\end{equation}
Here, $\underline{q}_H$ and $\overline{q}_H$ are the lower and upper Allegro joint limits, and $\operatorname{clip}$ acts elementwise. The gain scales closing displacement rather than controller stiffness. UGP additionally uses adaptive contact acquisition and holding-force feedback during execution. These are post-optimization control features, not grasp-energy terms. Consequently, lift outcomes compare the complete generation-and-execution pipelines rather than isolating the optimization objective.

\subsection{Candidate selection, metrics, and timing}

In the 50-grasp simulation comparisons, each object contributes a fixed set of 50 accepted candidates, without replacement after subsequent planning or lift failures. DexGraspNet generates 50-candidate CUDA batches with 4,000 optimization iterations and examines candidates in generation order until 50 pass all five gates. Its candidate prefix ends at the 50th passing grasp, whereas its generated-candidate count includes the remainder of the final batch. UGP uses its 50 reported, audit-passing refined outputs per object. A simulated lift succeeds when the commanded motion completes and the final object-height increase is at least $5\,\mathrm{cm}$. The stricter diagnostic requires a final vertical displacement between $5$ and $15\,\mathrm{cm}$ and lateral displacement of at most $15\,\mathrm{cm}$. Hardware success requires completing the commanded lift while retaining the object. Since hardware object height was not recorded, this label is not directly equivalent to the simulation threshold. Planning failures and timeouts count as unsuccessful trials.

Five-gate acceptance is the accepted count divided by the candidate prefix. Selected-cohort lift success is the successful lift count divided by the selected count, while candidate-to-lift yield uses the candidate prefix as its denominator. For UGP, prefix-based metrics describe its reported output stream, not raw optimization efficiency, because internal rejections and restarts were not recorded. DexGraspNet runtime includes generation and five-gate evaluation for every complete batch required to obtain 50 accepted grasps. UGP runtime includes generation and internal checks. Both exclude subsequent execution, lift testing, and visualization. These method-specific timing boundaries do not represent matched end-to-end runtimes.

\subsection{23-object results and computational cost}
\label{sec:results_23_objects}

Each method contributed 1,150 five-gate-passing grasps. UGP achieved 626 lifts of at least $5\,\mathrm{cm}$ (54.43\%), compared with 494 (42.96\%) for DexGraspNet, an increase of 132 lifts and 11.48 percentage points (Table~\ref{tab:simulation_23}). UGP achieved more lifts on 16 objects and fewer lifts on seven, showing that the improvement was not uniform across objects.

\begin{table}[t]
\centering
\caption{Per-object lifts among 50 selected grasps. $N$: DexGraspNet prefix; D/U: DexGraspNet/UGP lifts $\geq5\,\mathrm{cm}$; $\Delta=\mathrm{U}-\mathrm{D}$. The higher lift count for each object is bolded.}
\label{tab:simulation_23}
\footnotesize
\setlength{\tabcolsep}{3pt}
\renewcommand{\arraystretch}{1.1}
\begin{tabular*}{\columnwidth}{@{\extracolsep{\fill}}lrrrrlrrrr@{}}
\toprule
Object & $N$ & D & U & $\Delta$ & Object & $N$ & D & U & $\Delta$ \\
\midrule
Cocovita carton & 210 & 26 & \textbf{30} & $+4$ & Oil spray & 163 & 26 & \textbf{32} & $+6$ \\
Bodywash & 196 & 21 & \textbf{29} & $+8$ & Olive oil & 240 & 17 & \textbf{26} & $+9$ \\
Glass A & 251 & \textbf{23} & 21 & $-2$ & Pringles & 150 & 17 & \textbf{34} & $+17$ \\
Glass B & 290 & 24 & \textbf{25} & $+1$ & Pomegranate & 283 & \textbf{22} & 9 & $-13$ \\
Jam jar & 266 & \textbf{34} & 33 & $-1$ & Salt bottle & 180 & 25 & \textbf{26} & $+1$ \\
Juice bottle & 246 & 15 & \textbf{30} & $+15$ & Small can & 597 & \textbf{32} & 29 & $-3$ \\
Ketchup bottle & 173 & 20 & \textbf{33} & $+13$ & Storage cont. & 207 & 17 & \textbf{24} & $+7$ \\
Kitchen shredder & 163 & 22 & \textbf{39} & $+17$ & Tissue box & 229 & 10 & \textbf{27} & $+17$ \\
Lemon & 1030 & \textbf{25} & 20 & $-5$ & Tissue roll & 259 & \textbf{32} & 23 & $-9$ \\
Lunch box & 463 & \textbf{14} & 11 & $-3$ & Toilet cleaner & 188 & 17 & \textbf{36} & $+19$ \\
Mixer jar & 198 & 20 & \textbf{35} & $+15$ & Vase & 538 & 21 & \textbf{37} & $+16$ \\
Moisturiser & 246 & 14 & \textbf{17} & $+3$ & & & & & \\
\midrule
\multicolumn{10}{c}{\textbf{Total:} $N=6{,}766$, $\mathrm{D}=494$, $\mathbf{U=626}$, $\Delta=+132$} \\
\bottomrule
\end{tabular*}
\end{table}

DexGraspNet examined an exact prefix of 6,766 candidates, although 7,250 were generated because complete batches were processed. This corresponds to a five-gate acceptance rate of 17.00\% and a candidate-to-lift yield of 7.30\%. UGP returned 1,150 accepted candidates, but its rejected initializations and internal restarts were not recorded. Its raw candidate efficiency therefore cannot be compared directly with that of DexGraspNet.

Among the selected DexGraspNet grasps, 477 satisfied the stricter displacement criterion, 17 satisfied only the $5\,\mathrm{cm}$ height criterion, 650 failed to reach $5\,\mathrm{cm}$, and six failed during motion planning. The strict success rate was 41.48\%. Thus, passing the five-gate audit does not guarantee successful execution or object retention.

\paragraph{Computational cost} The amortized recorded time per selected five-gate-passing grasp is 0.453 min for DexGraspNet, comprising 0.198 min for generation and 0.255 min for filtering, compared with 3.768 min for UGP generation and internal checks. These values divide each method's accumulated time by its 1,150 selected grasps, including the cost of rejected candidates for DexGraspNet. The timing boundaries differ, and UGP's separate timing run used two overlapping object-level workers; these averages therefore do not represent matched end-to-end runtimes. UGP's higher acceptance rate should not be interpreted as a runtime improvement.

\subsection{Cumulative ablation: simulated lift success}
\label{sec:ablations}

All ablation variants retain the DexGraspNet objective. As Table~\ref{tab:ablation_variants} shows, A1 adds grasp IK; A2 adds pregrasp IK; A3 adds workspace, joint-limit, and posture terms; and A4 adds table, object, self-collision, and Franka-Allegro constraints. Translation-selective gradient blocking is disabled in A1 through A4. A0 (DexGraspNet alone) and A5 (full UGP with contact-aware coupling) provide contextual references.

\begin{table}[t]
\centering
\caption{Components added to DexGraspNet. Gradient blocking is disabled in A1 through A4; A0 and A5 are contextual references. DGN denotes DexGraspNet.}
\label{tab:ablation_variants}
\footnotesize
\setlength{\tabcolsep}{3pt}
\renewcommand{\arraystretch}{1.1}
\begin{tabular*}{\columnwidth}{@{\extracolsep{\fill}}lccccc@{}}
\toprule
Variant & \shortstack{Grasp\\IK} & \shortstack{Pregrasp\\IK} & \shortstack{Robot\\constraints} & Collisions & \shortstack{Contact\\coupling} \\
\midrule
A0: DGN & - & - & - & - & - \\
A1 & $\checkmark$ & - & - & - & - \\
A2 & $\checkmark$ & $\checkmark$ & - & - & - \\
A3 & $\checkmark$ & $\checkmark$ & $\checkmark$ & - & - \\
A4 & $\checkmark$ & $\checkmark$ & $\checkmark$ & $\checkmark$ & - \\
A5: UGP & $\checkmark$ & $\checkmark$ & $\checkmark$ & $\checkmark$ & $\checkmark$ \\
\bottomrule
\end{tabular*}
\end{table}

For bottle, cube box, brick, tissue roll, and cola can, A1 through A4 share the same 20 ordered slots, corresponding to slots 0 through 19 of a completed 50-slot cohort. They also share the same geometry, pose, surface samples, and object-specific seed, giving 100 slots per variant. Infeasible slots are not replaced. DexGraspNet grasp generation uses 6,000 iterations. The subsequent robot-aware refinement uses differentiable Franka forward kinematics (FK) and up to 32,000 Adam steps with 31 scheduled restarts; this ablation protocol differs from the main configuration in Sec.~\ref{sec:ugp_optimization}. Contact thresholds are $E_{\mathrm{fc}}\leq0.3$, $E_{\mathrm{dis}}\leq5\,\mathrm{mm}$, and $E_{\mathrm{pen}}\leq1\,\mathrm{mm}$; IK tolerances are $5\,\mathrm{mm}$ and $0.05\,\mathrm{rad}$. A4 uses robot-table, robot self-collision, robot-object, and Franka-Allegro margins of $25\,\mathrm{mm}$, $2\,\mathrm{mm}$, $5\,\mathrm{mm}$, and $2\,\mathrm{mm}$, respectively.

A0 samples 20 candidates without replacement from each object's first unfiltered 50-candidate, 4,000-iteration batch, independently of gate and lift outcomes (seed 20260915; object-specific streams). It is an archived reference, not a matched rerun of A1 through A4. All variants use 20 candidates per object and 100 per variant in Table~\ref{tab:ablation_results}. For A0, gate-rejected candidates remain in the denominator and count as unsuccessful, although no lift is attempted.

\begin{table}[t]
\centering
\caption{Ablation lift success ($\geq5\,\mathrm{cm}$): 20 candidates per object and 100 per variant, retaining unsuccessful candidates in the denominator. Generation time is in min/candidate; starred A0/A5 values are separate-run reference averages.}
\label{tab:ablation_results}
\footnotesize
\setlength{\tabcolsep}{3pt}
\renewcommand{\arraystretch}{1.1}
\begin{tabular*}{\columnwidth}{@{\extracolsep{\fill}}lrrrrrrr@{}}
\toprule
Variant & Bottle & \shortstack{Cube\\box} & Brick & \shortstack{Tissue\\roll} & \shortstack{Cola\\can} & Aggregate & \shortstack{Gen. time\\(min/candidate)} \\
\midrule
A0: DGN & 3/20 & 4/20 & 2/20 & 0/20 & 3/20 & 12/100 (12\%) & $0.060^{*}$ \\
A1 & 1/20 & 4/20 & 5/20 & 0/20 & 5/20 & 15/100 (15\%) & 0.683 \\
A2 & 1/20 & 5/20 & 3/20 & 0/20 & 6/20 & 15/100 (15\%) & 0.708 \\
A3 & 4/20 & 7/20 & 6/20 & 4/20 & 8/20 & 29/100 (29\%) & 0.697 \\
A4 & 7/20 & 9/20 & 8/20 & 6/20 & 10/20 & 40/100 (40\%) & 1.200 \\
A5: UGP & 11/20 & 13/20 & 17/20 & 12/20 & 13/20 & \textbf{66/100 (66\%)} & $3.770^{*}$ \\
\bottomrule
\end{tabular*}
\end{table}

\paragraph{Lift outcomes}
A1 and A2 both achieve 15/100 lifts: adding pregrasp IK produces no aggregate lift gain in this sample. Adding the robot-constraint group raises success to 29/100 in A3, an increase of 14 percentage points, and collision terms raise it to 40/100 in A4, a further increase of 11 points. Both increases occur on all five objects. Full UGP achieves 66/100, compared with 12/100 for A0. These results support the cumulative robot-constraint and collision additions under the tested protocol; the 26-point difference between A4 and A5 does not isolate contact-aware coupling because A5 is a contextual reference.

\paragraph{Ablation timing}
A1 through A3 take 0.683, 0.708, and 0.697 min/candidate, respectively. A3 achieves more successful lifts than A1 and A2 with little change in generation time. A4 further improves lift success, but generation takes 1.200 min/candidate. For reference, A0 and A5 average 0.060 and 3.770 min/candidate, respectively.

\subsection{Conditional sim-to-real transfer}
\label{sec:five_object_transfer}

We use a five-object reference set comprising a bottle, cube box, brick, cola can, and tissue roll. The simulation and real-robot platforms are shown in Fig.~\ref{fig:five_object_setup}(b). We first compare simulated lift performance and then test selected simulation-successful grasps on the real robot.

\paragraph{Simulation comparison}
UGP achieved 165/250 simulated lifts (66.00\%), compared with 143/250 (57.20\%) for DexGraspNet, an increase of 22 lifts and 8.80 percentage points (Fig.~\ref{fig:five_object_comparison}). UGP reported exactly 50 candidates per object, giving a total prefix of 250, whereas DexGraspNet required a prefix of 1,059 candidates. DexGraspNet generated 1,200 candidates because complete batches were processed. These counts correspond to reported acceptance rates of 100\% and 23.61\% and candidate-to-lift yields of 66.00\% and 13.50\%, respectively. DexGraspNet performed better only on the cola can, with 33 lifts compared with 29 for UGP. Its stricter result was 133/250 (53.20\%); the corresponding UGP count was not recorded. Because UGP's internal rejections and restarts were not recorded, the candidate-prefix comparison does not measure raw optimization efficiency or runtime.

\begin{figure}[t]
\centering
\includegraphics[width=1\columnwidth]{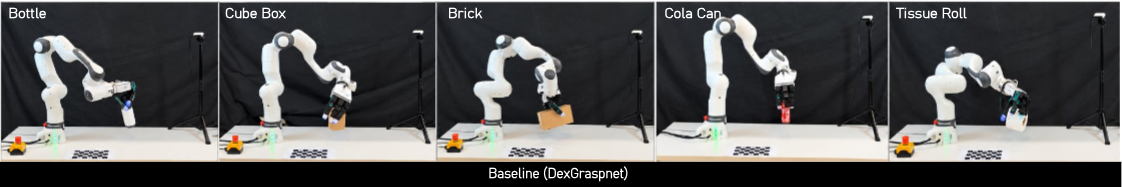}
\par\smallskip
\includegraphics[width=1\columnwidth]{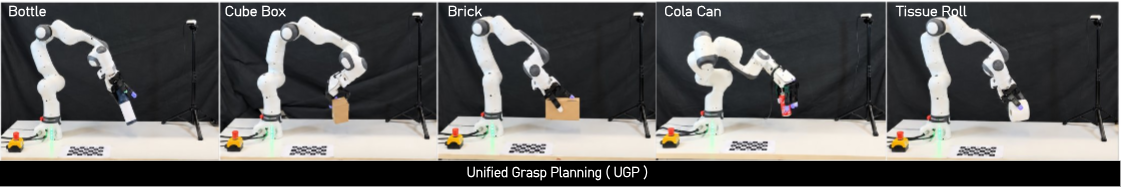}
\caption{Representative successful hardware lifts for DexGraspNet (top) and UGP (bottom). Left to right: bottle, cube box, brick, cola can, and tissue roll. Reported failures are summarized in Table~\ref{tab:hardware_results}.}
\label{fig:hardware_execution_examples}
\end{figure}

\paragraph{Conditional real-robot transfer}
Each method contributes five simulation-successful grasps per object, giving 25 trials per method. DexGraspNet samples without replacement from the upper half of grasps ranked by the number of hand contact points within $2\,\mathrm{mm}$ of the mesh, including boundary ties. UGP samples randomly from its simulation-successful grasps without established identical contact conditioning. The contact ranking is a geometric near-contact measure, not a force measurement, and the two hardware cohorts therefore have different selection criteria. Representative successful executions are shown in Fig.~\ref{fig:hardware_execution_examples}.

UGP succeeds in 21/25 trials (84\%), compared with 18/25 (72\%) for DexGraspNet, a difference of three trials (Table~\ref{tab:hardware_results}). Because the trials include only simulation-successful grasps and use small, differently selected cohorts, they measure conditional sim-to-real transfer rather than overall hardware success.

\begin{table}[t]
\centering
\caption{Hardware outcomes for five simulation-successful grasps per object. DGN denotes DexGraspNet; success requires completing the commanded lift while retaining the object.}
\label{tab:hardware_results}
\footnotesize
\setlength{\tabcolsep}{3pt}
\renewcommand{\arraystretch}{1.1}
\newcolumntype{Y}{>{\raggedright\arraybackslash}X}
\begin{tabularx}{\columnwidth}{@{}lccYY@{}}
\toprule
& \multicolumn{2}{c}{Successful trials} & \multicolumn{2}{c}{Reported failures (count)}\\
\cmidrule(lr){2-3}\cmidrule(lr){4-5}
Object & DGN & UGP & DGN & UGP\\
\midrule
Bottle & 4/5 & 4/5 & object collision (1) & slip / not retained (1)\\
Cube box & 4/5 & 4/5 & singularity / no plan (1) & joint-limit (1)\\
Brick & 3/5 & 4/5 & object collision (2) & joint-limit (1)\\
Cola can & 4/5 & 5/5 & timeout (1) & --\\
Tissue roll & 3/5 & 4/5 & singularity / no plan (2) & joint-limit (1)\\
\midrule
\textbf{Total} & \textbf{18/25 (72\%)} & \textbf{21/25 (84\%)} & collisions (3); singularity/no plan (3); timeout (1) & joint-limit (3); slip (1)\\
\bottomrule
\end{tabularx}
\vspace{-1.0mm}
\end{table}

\vspace{-1.0mm}






\section{Conclusion}
\label{sec:conclusion}

UGP shows that robot- and scene-aware refinement can improve the deployability of object-centric dexterous grasps while retaining the original hand-object objective. Across 23 objects, the full pipeline raises simulated lift success from 42.96\% to 54.43\%, and the ablation supports cumulative benefits from robot and collision constraints. However, endpoint feasibility alone does not ensure successful execution or retention. The study is limited by higher computational cost, approximate meshes, conditional hardware cohorts, incomplete attempt accounting, and execution-control differences. Unseen-category generalization and transfer to other robot and gripper systems were not evaluated.



\
\bibliographystyle{IEEEtran}
\bibliography{references}

\end{document}